\documentclass[letterpaper]{article} 
\usepackage{aaai2027}  
\usepackage[hyphens]{url}  
\usepackage{graphicx} 
\usepackage{natbib}  
\usepackage{caption} 
\usepackage{algorithm}
\usepackage{algorithmic}

\usepackage{newfloat}
\usepackage{listings}
\DeclareCaptionStyle{ruled}{labelfont=normalfont,labelsep=colon,strut=off} 
\floatstyle{ruled}
\newfloat{listing}{tb}{lst}{}
\floatname{listing}{Listing}

\usepackage{booktabs}

\usepackage{amsmath}   
\usepackage{amsfonts}  
\usepackage{amssymb}   
\usepackage{multirow}
\usepackage{xspace}
\usepackage{adjustbox}
\usepackage{booktabs}
\usepackage{xcolor}
\usepackage[table]{xcolor}
\usepackage{tabularx}

\newcommand{\method}{APREC\xspace}

\newcommand{\basea}{ReRef\xspace}
\newcommand{\baseb}{SUnsET\xspace}
\newcommand{\based}{HiGoE\xspace}

\title{\method: Adaptive Preservation with Residual Evidence-Grounded Correction for Event-Centric Multi-Document Summarization under Imperfect Supervision}

\author{
    Mengna Zhu\textsuperscript{\rm 1},
    Yan Yu\textsuperscript{\rm 1},
    Zhenyu Song\textsuperscript{\rm 1},
    Haoyu Yang\textsuperscript{\rm 1},\\
    Mao Wang\textsuperscript{\rm 1}\corresponding,
    Lei Hou\textsuperscript{\rm 2}\corresponding,
    Jibing Wu\textsuperscript{\rm 1},
    Juanzi Li\textsuperscript{\rm 2}
}
\affiliations{
    \textsuperscript{\rm 1}National Key Laboratory for Big Data and Decision, National University of Defense Technology\\
    \textsuperscript{\rm 2}Department of Computer Science and Technology, Tsinghua University, Beijing

    zhumengna16@nudt.edu.cn
}

\begin{document}

\maketitle

\begin{abstract}
Event-centric multi-document summarization integrates facts scattered across news reports into comprehensive, concise, and source-grounded summaries, facilitating rapid understanding of complex events and supporting timely responses. Since manual annotation at scale is costly, some benchmarks attempt to construct data automatically, although the quality and utility of such data as supervision remain insufficiently examined. We therefore conduct a bidirectional audit of atomic event facts and identify substantial misalignment between source documents and reference summaries. The audit reveals systematic unsupported claims and omissions of salient information, which may make models trained directly on these references prone to reproducing the same deficiencies.
To retain the scalability of automatic supervision while mitigating its limitations, we propose an evidence-grounded iterative correction framework, \method, for event-centric multi-document summarization task under imperfect supervision. It first selects reliable training pairs using audit-derived criteria to obtain an adapted draft generator. During inference, it constructs a traceable evidence bank that links atomic facts to source spans, identifies unsupported claims and residual evidence, and applies constrained revisions while preserving verified content. A deterministic acceptance mechanism retains only revisions that improve source support or information coverage without introducing excessive changes.
Experiments on the task-specific benchmark EventSum show that our framework consistently improves both text quality and event information coverage, with particularly strong gains of nearly 50\% in causal and temporal recall compared with the baselines. Further analysis confirms the effectiveness of the core components of our method.\footnote{Accepted by AAAI 2027. Extension Version.}
\end{abstract}


\section{Introduction}

Event-centric multi-document summarization aims to summarize how an event develops over time, such as a major earthquake, forest fire, or sporting competition. It integrates facts scattered across multiple news reports into a comprehensive, concise, and source-grounded summary, enabling rapid understanding of complex events and supporting applications such as opinion mining, intelligent assistants, and emergency response~\citep{opinion-mining,emergency,emergency-res,urologin2018sentiment}. Since large-scale manual annotation is difficult and costly, benchmarks such as WikiSum~\citep{wikisum} and EventSum~\citep{eventsum} derive supervision from existing encyclopedic or event entries and their associated documents. Although this construction method improves scalability, the usefulness of the resulting supervision depends on how well the entries align with the collected sources. Existing studies on EventSum mainly evaluate large language models against human-written test references, while the role and reliability of its automatically constructed training data remain insufficiently examined.

\begin{figure}[t]
\centering
\includegraphics[width=1.0\linewidth]{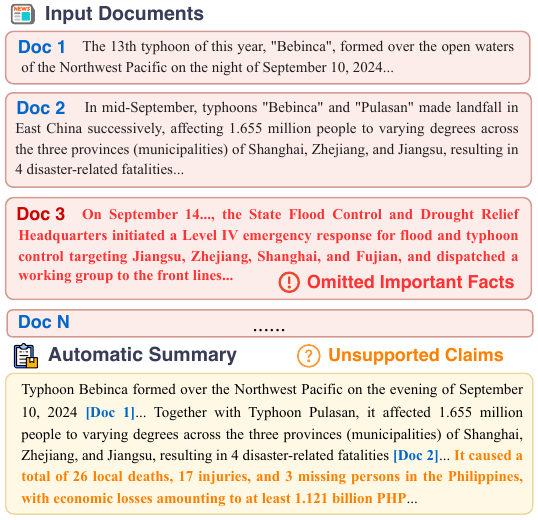}
\caption{Illustration of bidirectional misalignment between source documents and reference summaries.}
\label{fig:misalignment}
\end{figure}

Automatic construction may introduce misalignment between source documents and references when relevant documents are not retrieved, citation links are incomplete, or external information remains in the reference. Consequently, a reference may contain claims unsupported by the available documents or omit salient facts explicitly reported in them. Figure~\ref{fig:misalignment} illustrates both problems using Typhoon Bebinca as an example. Casualty and economic loss figures attributed to the Philippines are unsupported by the constructed source cluster, while disaster response measures reported in another document are absent from the reference.

To examine how widespread this misalignment is, we conduct a bidirectional audit of atomic event facts between reference summaries and their source document clusters. We assess whether each reference claim is supported by the source documents and whether salient source facts are adequately covered by the reference. The results show that both problems are systematic, with information omission substantially more prevalent than unsupported content. Omissions are particularly concentrated in causal relations and downstream developments such as response progress and subsequent impact. Our experiments further show that supervised fine-tuning on these imperfect references provides no consistent benefit and reduces performance on nearly all evaluated metrics, which suggest that models trained on imperfect data may reproduce failure modes, thereby compromising summary reliability.

Considering both failure modes, effective mitigation requires interventions at both training and inference time. Training-side filtering can reduce exposure to unreliable references, but it cannot recover information already missing from the supervision. At inference time, existing correction methods mainly target unsupported claims~\citep{selfrefine,gou2024critic,chain-of-verification}, while evidence-augmented approaches typically use selected evidence to guide initial generation~\citep{SUnsET-2025,ReREF-2025,HiGoE-2026}. These methods therefore provide limited support for identifying salient information omitted from an existing draft. Since our audit shows that omission is the dominant form of misalignment, an inference-time mechanism is needed to jointly correct unsupported claims and recover missing content.

To preserve the scalability of automatic supervision while addressing both failure modes, we propose \method, an iterative framework that achieves adaptive preservation through residual evidence-grounded correction. It first applies the audit criteria to select reliable training pairs and trains a task-adapted draft generator on the filtered data. During inference, we construct a traceable evidence bank that links atomic facts to verbatim source spans and aligns it with the current summary. This alignment identifies unsupported claims and residual evidence, namely salient source facts not yet covered by the draft. Evidence-constrained revision then corrects unsupported content and incorporates missing information while preserving verified claims. A deterministic acceptance mechanism retains a revision only when it improves source support or information coverage without degrading the other dimension or exceeding a fixed edit budget. Rejected candidates do not terminate the process, which continues until convergence or the maximum number of iterations is reached.

To evaluate the effectiveness of \method, we conduct experiments on EventSum. Its training, validation, and test sets are all automatically constructed, while the test set is additionally annotated by humans with structured event, causal, and temporal information for fine-grained evaluation, which makes EventSum well suited for our analysis. Experimental results show that our framework consistently improves both text quality and event information coverage, with particularly strong gains in causal and temporal recall.

Our contributions can be summarized as follows.

(1) \textbf{Bidirectional audit of misalignment.} We systematically assess automatically constructed references along two complementary dimensions, source support and salient fact coverage. Unsupported claims account for approximately 14 to 18 percent of reference content, while more than 45 percent of salient source facts are omitted, demonstrating that imperfect supervision involves both unsupported content and substantial information loss.

(2) \textbf{Residual evidence-grounded iterative correction.} We propose \method, which integrates audit-guided data selection with inference-time evidence alignment in a unified framework. By jointly identifying unsupported claims and residual evidence, it revises unsupported content, recovers omitted information, and adaptively preserves verified claims through a deterministic acceptance mechanism.

(3) \textbf{Comprehensive experimental validation.} Experiments across multiple backbones demonstrate consistent improvements in text quality and event information coverage, with gains of nearly 50\% in causal and temporal recall. Further analyses confirm the complementary roles and effectiveness of data selection and adaptive correction.

\section{Related Work}

In this section, we review related work from four following perspectives most relevant to our study.

\paragraph{Multi-Document Summarization.}
Multi-document summarization integrates information from multiple related sources into a coherent summary. Existing datasets cover diverse domains and construction settings. Multi-News uses editor-written news digests~\citep{multi-news}, while WikiSum and WCEP align Wikipedia content with cited or related documents~\citep{wikisum,wcep}. EventSum extends MDS to event-centric summarization by using automatically constructed references for training and human-written summaries for testing~\citep{eventsum}. Unlike conventional MDS, event-centric summarization requires both broad information coverage and accurate modeling of event developments and relations. Although prior work has studied scalable data construction and factual errors in summaries~\citep{neural_text_summarization,maynez2020faithfulness}, source-reference misalignment in event-centric MDS remains insufficiently examined, especially when salient event facts are omitted. We address this issue through a bidirectional audit of atomic event facts.

\paragraph{Evidence-Augmented Summarization.}
Prior work improves summary grounding by selecting relevant evidence before or during generation. Representative approaches jointly generate citation-linked evidence and summaries~\citep{SUnsET-2025}, rank documents and filter discourse units to retain supporting content~\citep{ReREF-2025}, or retrieve relevant propositions from hierarchical evidence graphs~\citep{HiGoE-2026}. The selected evidence is typically used to guide initial summary generation. In contrast, \method{} constructs a traceable evidence bank after draft generation and aligns it with the current summary to identify both unsupported claims and salient source information missing from the draft.

\paragraph{Iterative Refinement.}
Large language models can improve initial outputs through repeated feedback and revision. Self-Refine~\citep{selfrefine} and Reflexion~\citep{shinn2023reflexion} rely on model-generated feedback, while CRITIC~\citep{gou2024critic} incorporates external verification. RARR~\citep{rarr} and Chain-of-Verification~\citep{chain-of-verification} retrieve evidence to revise unsupported claims, often after decomposing generated text into atomic facts~\citep{factscore}. These methods primarily focus on removing unsupported content and may overlook salient facts absent from the draft. Their effectiveness also depends on the reliability of the feedback and retrieved evidence~\citep{huang2024selfcorrect}. \method{} instead performs bidirectional evidence alignment and accepts only revisions that improve source support or information coverage while preserving verified content.

\paragraph{Learning from Imperfect References.}
Noisy supervision has been widely studied in classification~\citep{song2022survey} and text generation~\citep{kang2020loss,maynez2020faithfulness}. Common approaches filter or reweight noisy examples~\citep{kang2020loss} or construct smaller sets of high-quality supervision~\citep{zhou2023lima}. These methods primarily address incorrect supervision before training and provide limited support for information omitted from the references. \method{} combines audit-guided data selection with inference-time correction, using the source documents to recover missing event information for each input cluster.

\section{Data Audit}
\label{sec:audit}

To quantify the misalignment identified above, we conduct a bidirectional audit of atomic event facts between source documents and reference summaries. We examine whether reference claims are supported by the sources and whether salient source facts are adequately covered by the reference. These two directions respectively capture unsupported content and information omission.~\footnote{More audit Details can be seen in Appendix A.}

\paragraph{Audit Setup.}
Let $\mathcal{D}={d_1,\ldots,d_n}$ denote a source document cluster, and let $Y$ denote its reference summary. We decompose $Y$ into a set of atomic claims $\mathcal{C}(Y)$. We also extract candidate facts from $\mathcal{D}$ according to a fixed taxonomy of seven event categories covering time, location, person, casualty figures, cause, response, and impact. A candidate fact is retained in $\mathcal{F}(\mathcal{D})$ only if it is grounded in at least one document. This requirement removes extraction artifacts that may arise when multiple documents are processed jointly.

For each claim, we independently assess its support against every document in $\mathcal{D}$. The document-level judgments are aggregated into one of three labels, supported, partially supported, or unsupported, based on the strongest support found in the cluster. Let $\mathcal{C}_{\mathrm{sup}}(Y)$ denote the subset of supported claims in $\mathcal{C}(Y)$. The source support score is defined as

\begin{equation}
A_{\mathrm{sup}} = 
\frac{
\left|\mathcal{C}_{\mathrm{sup}}(Y)\right|
}{
\left|\mathcal{C}(Y)\right|
}
\end{equation}

For each retained fact $f\in\mathcal{F}(\mathcal{D})$, we assess whether it is expressed in the full reference summary. Each fact is labeled as covered, partially covered, or not covered. Paraphrases and equivalent units or scales are treated as valid coverage. Let $\mathcal{F}_{\mathrm{cov}}(\mathcal{D})$ denote the subset of covered facts. The salient fact coverage score is defined as

\begin{equation}
A_{\mathrm{cov}} = 
\frac{
\left|\mathcal{F}_{\mathrm{cov}}(\mathcal{D})\right|
}{
\left|\mathcal{F}(\mathcal{D})\right|
}
\end{equation}

Partially covered facts are tracked separately and are not counted as omissions. Partially supported claims are treated as unsupported, adopting a stricter criterion.

\begin{figure}[t]
\centering
\includegraphics[width=1.0\linewidth]{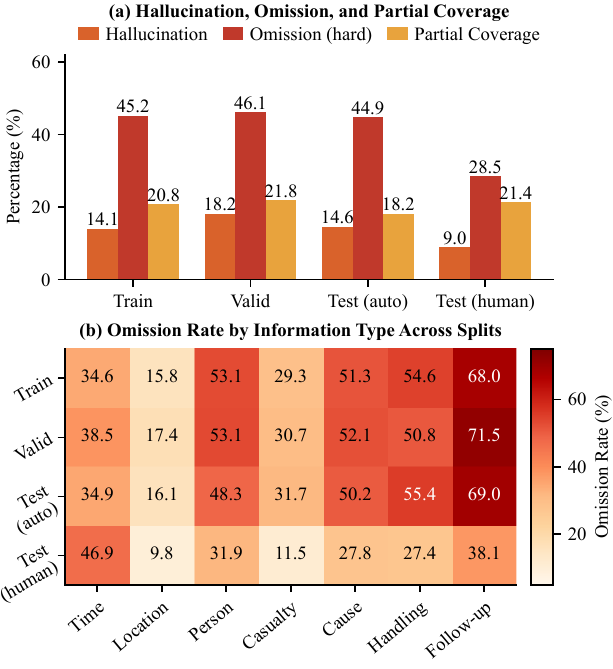}
\caption{Bidirectional audit results on EventSum.}
\label{fig:audit}
\end{figure}

\paragraph{Audit Results.}
Figure~\ref{fig:audit} shows that misalignment between sources and references is systematic in the automatically constructed data. Unsupported claims account for approximately 14 to 18 percent of the reference content in the training and validation sets, while more than 45 percent of salient source facts are omitted. The consistent patterns across both splits indicate that these problems are persistent.

The two directions also capture distinct failure modes. Omissions are concentrated in causal relations and downstream developments such as response progress and subsequent impact, whereas unsupported claims are more evenly distributed across information categories. Source support and salient fact coverage should therefore be assessed separately.
The human-written test references contain substantially fewer unsupported claims and omissions, with rates below 9 percent and 29 percent, respectively. This comparison indicates that automatic construction amplifies source-reference misalignment, although the remaining errors in human-written references also reflect the inherent difficulty of comprehensive event summarization. These findings support treating the training and validation references as imperfect supervision and motivate both stages of \method{}.

\section{Method}
\label{sec:method}

\begin{figure*}
\centering
\includegraphics[width=1.0\linewidth]{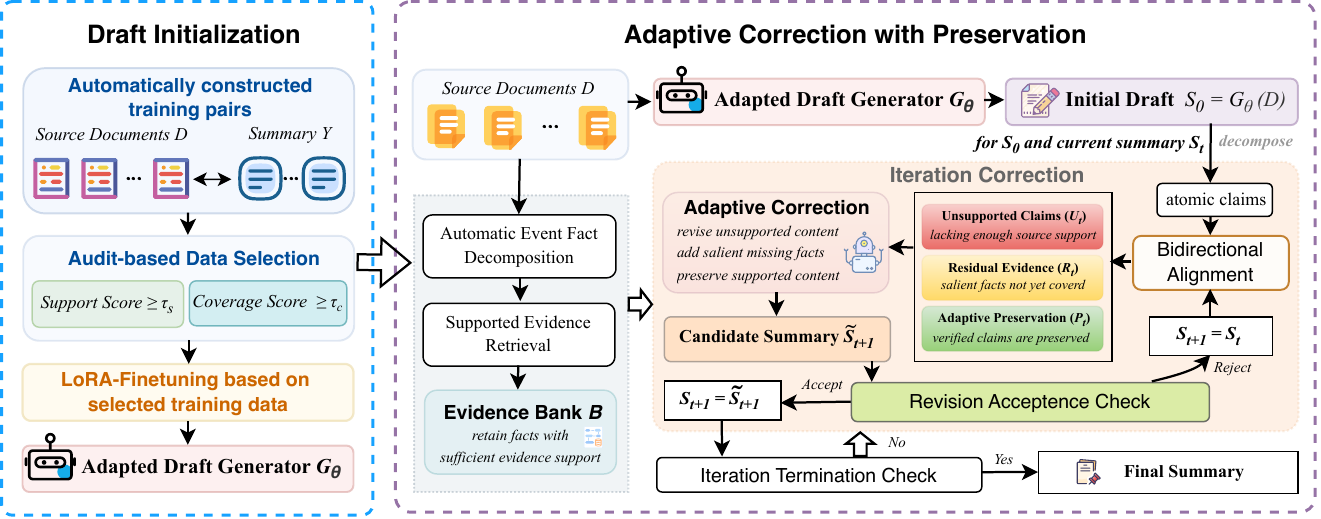}
\caption{Overview of \method. Data selection filters training pairs by source support and salient fact coverage to obtain a reliable draft generator. During inference, the summary is aligned with a traceable evidence bank to identify unsupported claims and residual evidence. Revisions are accepted only when they improve at least one dimension without degrading the other, while supported content is preserved. The process stops when both issues are resolved or the iteration limit is reached.}
\label{fig:method}
\end{figure*}

The preceding audit shows that automatically constructed references contain both unsupported claims and substantial information omissions. Training-side filtering can improve supervision quality, but it cannot recover missing information or eliminate errors in generated summaries. This motivates combining reliable data selection with source-grounded correction at inference time.
We propose \textbf{\method}, an evidence-grounded iterative correction framework for event-centric multi-document summarization under imperfect supervision. As shown in Figure~\ref{fig:method}, \method first selects reliable training pairs to obtain a task-adapted draft generator. During inference, it constructs a traceable evidence bank and aligns it with the current summary to identify unsupported claims and residual evidence, which refers to salient source facts not yet covered. The framework corrects unsupported content, incorporates missing information, and adaptively preserves verified claims under a deterministic acceptance mechanism.

\subsection{Draft Initialization}

Automatically constructed references vary in source support and information
coverage. Some contain claims that cannot be verified from the associated
documents, while others omit important event information. Training on all
instances may transfer both problems to the summarization model.

We use the same support and coverage proportions used to audit the data to
select training instances. A reference is retained only when both scores
reach a fixed threshold,

\begin{equation}
A_{\mathrm{sup}}(Y) \ge \tau_s, \qquad A_{\mathrm{cov}}(Y) \ge \tau_c,
\end{equation}

where $\tau_s = 0.9$ and $\tau_c = 0.7$, and $A_{\mathrm{sup}}$,
$A_{\mathrm{cov}}$ are computed following the same labeling convention
used earlier. The first condition reduces supervision from unverifiable
content. The second excludes incomplete references that provide weak
coverage supervision.

The retained instances are used to fine tune the backbone model with LoRA.
Given a document cluster, the resulting generator $G_{\theta}$ produces an
initial summary $S_0$, which provides a fluent and task adapted draft. It
is not assumed to be complete or fully supported, and its content is
checked directly against the source documents during correction.

\subsection{Evidence and Residuals}

We decompose the source documents into atomic event facts using the same taxonomy of 7 categories adopted in the data audit. These categories cover time, location, person, casualty figures, cause, response, and impact. Statements containing multiple independent facts are divided into separate units.

For each fact, we retrieve the source span that provides the strongest support. A candidate fact is retained only if it is grounded in at least one document in the cluster, while facts lacking sufficient textual evidence are discarded. The retained facts, together with their supporting spans, source positions, and salience scores, form the evidence bank $\mathcal{B}$. Because each supporting span is drawn directly from the source documents, every fact used during correction remains traceable to its original context. Salience scores distinguish important event information from repeated or secondary details, and only sufficiently salient facts are considered for incorporation.

At iteration $t$, the current summary $S_t$ is decomposed into atomic claims and aligned with the evidence bank in two directions. The first direction examines whether each summary claim is supported by the source documents. The judgments across documents are aggregated into supported, partially supported, or unsupported according to the strongest support found in the cluster. Following the audit convention, any claim that is not fully supported is added to the unsupported claim set $\mathcal{U}_t$ and marked for revision. Such a claim may be entirely unsupported or may contain an incorrect entity, number, location, or time expression.

The reverse direction examines whether each salient fact in the evidence bank is expressed in the current summary. Paraphrases and equivalent units or scales are treated as valid coverage. Facts labeled as not covered form the residual evidence set $\mathcal{R}_t$, while partially covered facts are considered sufficiently expressed and are excluded from the set. Residual evidence therefore represents salient source information that remains uncovered after accounting for the current summary.

Claims labeled as supported form the preservation set $\mathcal{P}_t$. The three sets jointly identify content that should be revised, added, or preserved during subsequent correction.

\subsection{Adaptive Correction}

The correction model $R_\phi$ takes the current summary $S_t$ together
with the unsupported claims $\mathcal{U}_t$, the residual evidence
$\mathcal{R}_t$, and the evidence bank $\mathcal{B}$, and produces a
candidate summary $\widetilde{S}_{t+1}$, for iterations up to a fixed
budget $T$.

Revision is restricted to content related to the detected discrepancies.
Unsupported content may be removed or replaced with a formulation grounded
in the retrieved evidence. Residual evidence may be incorporated into a
relevant sentence or expressed in a new sentence. Claims in the
preservation set $\mathcal{P}_t$ that do not require correction are kept
semantically unchanged.
This local correction differs from complete regeneration. A global rewrite
may alter correct information or introduce errors unrelated to the
detected problem. By narrowing the editing target, \method limits semantic
drift and makes each revision easier to verify.

After a candidate summary is generated, the same evidence alignment is repeated,
yielding $\tilde{n}_{t+1} = |\widetilde{\mathcal{U}}_{t+1}|$ unsupported
claims and $\tilde{m}_{t+1} = |\widetilde{\mathcal{R}}_{t+1}|$ residual
evidence items for the candidate, against $n_t = |\mathcal{U}_t|$ and
$m_t = |\mathcal{R}_t|$ for the current summary. The candidate is accepted
if and only if

\begin{equation}
\begin{aligned}
&\tilde{n}_{t+1} \le n_t
\quad\text{and}\quad
\tilde{m}_{t+1} \le m_t, \\
&\tilde{n}_{t+1} < n_t
\quad\text{or}\quad
\tilde{m}_{t+1} < m_t,
\end{aligned}
\end{equation}

that is, the candidate must improve at least one dimension without degrading the other. Moreover, the proportion of modified content must remain below a fixed threshold, and all newly introduced entities, numbers, locations, and time expressions must be directly supported by the source.

If the candidate satisfies this condition it becomes the new summary
$S_{t+1}$, otherwise the summary remains $S_t$ and correction proceeds to
the next iteration under the same budget, so a single rejected candidate
does not by itself end the process. For each instance, correction
terminates once one of two conditions is met, convergence when
$\mathcal{U}_t = \emptyset$ and $\mathcal{R}_t = \emptyset$, or the
iteration budget $T$ being reached. In either case the last accepted
summary is returned as the final output.

Through residual evidence grounded correction and adaptive preservation,
\method recovers information lost under imperfect supervision while
reducing overcorrection of content that is already supported.

\section{Experiments}
\label{sec:experiments}

\subsection{Experimental Setup}

\paragraph{Dataset and Evaluation Metrics.}
We conduct experiments on EventSum, which closely aligns with our setting of event-centric multi-document summarization under imperfect supervision. Its split design allows models to be trained on imperfect automatically constructed references and evaluated against human-written summaries with fine-grained event annotations.
Following evaluation setting relevant to EventSum, we also assess both overall summary quality and event information coverage. For text quality, we report ROUGE-1 (R-1), ROUGE-2 (R-2), and ROUGE-L (R-L)~\citep{lin2004rouge}, as well as BERTScore (BS)~\citep{zhang2019bertscore}. For event-level coverage, we report Event Recall (ER), Argument Recall (AR), Causal Recall (CR), and Temporal Recall (TR), which measure the preservation of salient event information in the generated summaries.

\paragraph{Backbones.}
We use three representative open-source instruction models with comparable model sizes and strong Chinese generation ability, including glm-4-9b-chat~\citep{glm2024chatglm}, InternLM3-8B-Instruct~\citep{cai2024internlm2} and Qwen2.5-7B-Instruct~\citep{qwen2}.

\paragraph{Baselines.}
We compare \method with several baselines, including direct generation, direct fine-tuning, and methods with different evidence selection and retrieval strategies.~\footnote{Implementation details are provided in Appendix B.}

\textbf{\textit{Base}} concatenates all input documents and prompts each backbone to generate a summary in a zero-shot setting.

\textbf{\textit{SFT}} fine-tunes each backbone on the full training set, with all other configurations kept
identical to \method. This baseline reflects the effect of learning
directly from imperfect references and allows us to assess whether
audit-guided filtering provides a more reliable supervision signal.

\textbf{\textit{\baseb}}~\citep{SUnsET-2025} jointly generates fine-grained textual evidence and a citation-grounded summary within a unified framework, explicitly linking generated summary content to its supporting source spans.

\textbf{\textit{\basea}}~\citep{ReREF-2025} jointly ranks source documents
and filters discourse units before generation to retain the most
summary-relevant content.

\textbf{\textit{\based}}~\citep{HiGoE-2026} organizes source content into a
hierarchical proposition graph and retrieves relevant evidence nodes to
guide summary generation.


\subsection{Main Results}

The main results are reported in Table~\ref{tab:main_results}. All values
are averaged over three independent runs. Key findings can be summarized as follows.

\begin{table*}
  \centering
  \renewcommand{\arraystretch}{1.0}
  \setlength{\tabcolsep}{3.5pt}

  \begin{tabular*}{\textwidth}{@{\extracolsep{\fill}} c c c c c c c c c c}
    \toprule
    \multirow{2}{*}{\textbf{Model}}
    & \multirow{2}{*}{\textbf{Method}}
    & \multicolumn{4}{c}{\textbf{Text Quality}}
    & \multicolumn{4}{c}{\textbf{Task-Specific}} \\
    \cmidrule(lr){3-6}
    \cmidrule(lr){7-10}
    & & \textbf{R-1} & \textbf{R-2} & \textbf{R-L} & \textbf{BS}
    & \textbf{ER} & \textbf{AR} & \textbf{CR} & \textbf{TR} \\
    \midrule

    \multirow{6}{*}{glm-4-9b-chat}
    & Base
    & 45.3{\tiny$\pm$0.1}
    & 24.6{\tiny$\pm$0.2}
    & 33.5{\tiny$\pm$0.2}
    & 80.2{\tiny$\pm$0.1}
    & 13.1{\tiny$\pm$0.8}
    & 31.4{\tiny$\pm$0.3}
    & 15.8{\tiny$\pm$0.4}
    & 15.7{\tiny$\pm$0.6} \\

    & SFT
    & 41.2{\tiny$\pm$1.0}
    & 24.1{\tiny$\pm$1.1}
    & 31.0{\tiny$\pm$1.1}
    & 78.0{\tiny$\pm$0.5}
    & 14.5{\tiny$\pm$1.5}
    & 26.9{\tiny$\pm$1.4}
    & 11.7{\tiny$\pm$1.2}
    & 14.2{\tiny$\pm$0.3} \\

    & \basea
    & 39.9{\tiny$\pm$0.3}
    & 22.3{\tiny$\pm$0.1}
    & 29.5{\tiny$\pm$0.2}
    & 77.5{\tiny$\pm$0.1}
    & 12.3{\tiny$\pm$0.2}
    & 25.4{\tiny$\pm$0.5}
    & 13.7{\tiny$\pm$1.2}
    & 15.1{\tiny$\pm$0.9} \\

    & \baseb
    & 42.8{\tiny$\pm$0.2}
    & 24.9{\tiny$\pm$0.2}
    & 31.6{\tiny$\pm$0.1}
    & 78.6{\tiny$\pm$0.1}
    & 17.7{\tiny$\pm$0.2}
    & 33.9{\tiny$\pm$0.4}
    & 23.3{\tiny$\pm$0.4}
    & 20.7{\tiny$\pm$1.2} \\

    & \based
    & 36.4{\tiny$\pm$0.2}
    & 15.7{\tiny$\pm$0.2}
    & 26.0{\tiny$\pm$0.1}
    & 77.3{\tiny$\pm$0.0}
    & 8.8{\tiny$\pm$0.2}
    & 20.7{\tiny$\pm$0.1}
    & 7.6{\tiny$\pm$0.7}
    & 8.0{\tiny$\pm$0.4} \\

    & Ours
    & 46.5{\tiny$\pm$0.0}
    & 27.2{\tiny$\pm$0.1}
    & 32.0{\tiny$\pm$0.1}
    & 81.5{\tiny$\pm$0.0}
    & 30.2{\tiny$\pm$0.5}
    & 49.6{\tiny$\pm$0.6}
    & 69.4{\tiny$\pm$0.5}
    & 56.6{\tiny$\pm$0.5} \\
    \midrule

    \multirow{6}{*}{InternLM3-8B-Instruct}
    & Base
    & 46.2{\tiny$\pm$0.2}
    & 25.0{\tiny$\pm$0.3}
    & 31.9{\tiny$\pm$0.2}
    & 81.2{\tiny$\pm$0.1}
    & 18.5{\tiny$\pm$0.3}
    & 36.1{\tiny$\pm$0.8}
    & 31.2{\tiny$\pm$0.3}
    & 25.9{\tiny$\pm$0.3} \\

    & SFT
    & 40.6{\tiny$\pm$0.9}
    & 23.8{\tiny$\pm$0.5}
    & 30.9{\tiny$\pm$0.7}
    & 78.9{\tiny$\pm$0.1}
    & 12.2{\tiny$\pm$0.3}
    & 21.7{\tiny$\pm$1.2}
    & 10.3{\tiny$\pm$0.8}
    & 14.0{\tiny$\pm$0.7} \\

    & \basea
    & 40.9{\tiny$\pm$0.3}
    & 22.9{\tiny$\pm$0.5}
    & 30.7{\tiny$\pm$0.6}
    & 78.2{\tiny$\pm$0.1}
    & 13.9{\tiny$\pm$0.3}
    & 27.9{\tiny$\pm$0.5}
    & 14.7{\tiny$\pm$1.3}
    & 13.9{\tiny$\pm$0.4} \\

    & \baseb
    & 44.0{\tiny$\pm$0.4}
    & 26.0{\tiny$\pm$0.4}
    & 33.0{\tiny$\pm$0.4}
    & 79.3{\tiny$\pm$0.1}
    & 19.6{\tiny$\pm$1.0}
    & 34.0{\tiny$\pm$0.8}
    & 23.5{\tiny$\pm$0.8}
    & 20.0{\tiny$\pm$0.6} \\

    & \based
    & 32.1{\tiny$\pm$0.2}
    & 11.9{\tiny$\pm$0.1}
    & 21.0{\tiny$\pm$0.3}
    & 77.0{\tiny$\pm$0.1}
    & 10.9{\tiny$\pm$0.4}
    & 31.0{\tiny$\pm$0.5}
    & 36.4{\tiny$\pm$1.0}
    & 29.7{\tiny$\pm$1.1} \\

    & Ours
    & 47.1{\tiny$\pm$0.1}
    & 26.3{\tiny$\pm$0.1}
    & 31.4{\tiny$\pm$0.1}
    & 81.5{\tiny$\pm$0.0}
    & 26.0{\tiny$\pm$0.2}
    & 45.6{\tiny$\pm$0.1}
    & 62.3{\tiny$\pm$1.0}
    & 52.0{\tiny$\pm$1.4} \\
    \midrule

    \multirow{6}{*}{Qwen2.5-7B-Instruct}
    & Base
    & 47.2{\tiny$\pm$0.4}
    & 27.4{\tiny$\pm$0.3}
    & 35.1{\tiny$\pm$0.2}
    & 79.7{\tiny$\pm$0.3}
    & 20.6{\tiny$\pm$0.5}
    & 38.6{\tiny$\pm$0.9}
    & 34.4{\tiny$\pm$1.8}
    & 25.1{\tiny$\pm$0.6} \\

    & SFT
    & 41.0{\tiny$\pm$0.5}
    & 24.1{\tiny$\pm$0.5}
    & 30.6{\tiny$\pm$0.4}
    & 77.5{\tiny$\pm$0.3}
    & 16.6{\tiny$\pm$0.2}
    & 27.8{\tiny$\pm$1.4}
    & 17.8{\tiny$\pm$0.5}
    & 15.4{\tiny$\pm$1.2} \\

    & \basea
    & 40.6{\tiny$\pm$0.2}
    & 22.6{\tiny$\pm$0.3}
    & 30.1{\tiny$\pm$0.3}
    & 77.9{\tiny$\pm$0.1}
    & 12.5{\tiny$\pm$0.1}
    & 27.7{\tiny$\pm$0.3}
    & 15.1{\tiny$\pm$1.0}
    & 14.4{\tiny$\pm$0.6} \\

    & \baseb
    & 42.9{\tiny$\pm$0.2}
    & 25.3{\tiny$\pm$0.3}
    & 32.1{\tiny$\pm$0.4}
    & 78.7{\tiny$\pm$0.0}
    & 17.7{\tiny$\pm$0.3}
    & 32.6{\tiny$\pm$0.4}
    & 20.0{\tiny$\pm$0.2}
    & 17.8{\tiny$\pm$0.6} \\

    & \based
    & 38.7{\tiny$\pm$0.3}
    & 17.6{\tiny$\pm$0.2}
    & 28.0{\tiny$\pm$0.2}
    & 78.2{\tiny$\pm$0.1}
    & 10.6{\tiny$\pm$0.2}
    & 24.6{\tiny$\pm$0.4}
    & 15.7{\tiny$\pm$0.6}
    & 10.9{\tiny$\pm$0.6} \\

    & Ours
    & 46.1{\tiny$\pm$0.1}
    & 27.1{\tiny$\pm$0.1}
    & 32.0{\tiny$\pm$0.1}
    & 81.3{\tiny$\pm$0.0}
    & 30.6{\tiny$\pm$0.1}
    & 49.1{\tiny$\pm$0.8}
    & 70.0{\tiny$\pm$0.4}
    & 56.5{\tiny$\pm$0.3} \\
    \bottomrule
  \end{tabular*}

  \caption{Performance of methods on EventSum. Values are reported as mean $\pm$ standard deviation over 3 independent runs.}
  \label{tab:main_results}
\end{table*}

\textbf{(1) Coverage gains are concentrated on relational information.}
\method{} improves ER and AR by 6.4--12.5 and 9.5--15.7 points over the
strongest competing result for each backbone, but improves CR and TR by a
much larger 25.9--46.1 and 22.3--35.9 points, mirroring the audit findings that omission is most severe for causal and
temporal facts. Notably, for Qwen2.5-7B-Instruct the strongest competing
result on every task-specific metric is the zero-shot Base model itself
rather than SFT or any evidence-aware baseline, and \method{} still
surpasses it by 10.0 to 35.6 points across ER, AR, CR, and TR, suggesting
that neither unfiltered fine-tuning nor the compared evidence selection
strategies reliably improve event-level coverage for this backbone.

\textbf{(2) Training on unfiltered references is consistently harmful.}
SFT falls below Base in 23 of 24 metric-backbone combinations, with
average drops of 5.3 (R-1), 9.9 (AR), 13.9 (CR), and 7.7 (TR) points,
consistent with the audit result that automatically constructed references
carry both unsupported claims and missing facts. The same pattern holds
for the remaining metrics, with average drops of 1.7 (R-2), 2.7 (R-L),
and 2.2 (BS) points. The single exception is Event Recall on
glm-4-9b-chat, where SFT scores 1.4 points above Base, the only
combination in which unfiltered fine-tuning does not clearly hurt.

\textbf{(3) \method{} improves coverage without sacrificing overall text
quality.} It obtains the highest BERTScore for every backbone, with the
largest margin over Base on Qwen2.5-7B-Instruct at 1.6 points. R-1 and
R-2 are comparable to or above Base for glm-4-9b-chat and
InternLM3-8B-Instruct, while R-L is consistently lower than Base across
all three backbones, by 1.5, 0.5, and 3.1 points respectively. This
consistent R-L gap, together with the BERTScore gain, suggests that
corrected summaries are phrased differently from the reference rather
than expressed less faithfully.

\textbf{(4) Correction is stable across repeated runs.}
Standard deviations for \method{} stay at or below 0.1 for text-quality
metrics and within 0.1--1.4 for task-specific metrics, generally the
smallest variance among all compared methods. This indicates that
allowing correction to continue after a rejected candidate, rather than
terminating at the first rejection, does not introduce additional
instability across runs.

\section{Further Analysis}
To further assess the effectiveness of our framework and the roles of its key components, we conduct additional analyses on Qwen2.5-7B-Instruct, focusing on component contributions and the effect of corrector scale.

\subsection{Ablation Studies}

We ablate data selection and iterative correction to determine whether they contribute independently or whether either component can compensate for the other.

\begin{figure}
\centering
\includegraphics[width=0.81\linewidth]{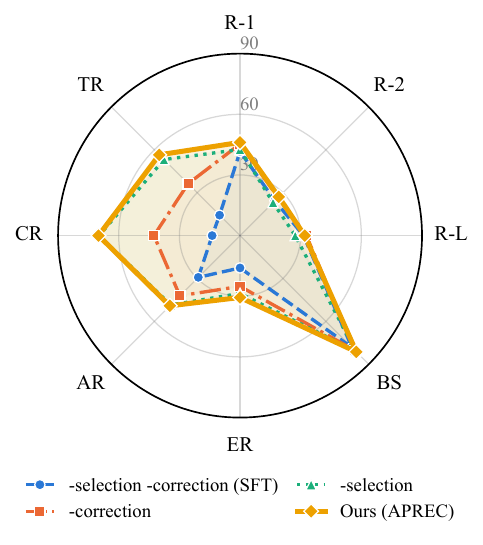}
\caption{Ablation results on Qwen2.5-7B-Instruct.}
\label{fig:ablation_radar}
\end{figure}

As can be seen in Figure~\ref{fig:ablation_radar}, data selection and iterative correction make distinct and complementary contributions. Correction accounts for most of the improvement in event information coverage. Applying correction to the unfiltered model increases CR from 17.8 to 70.0 and TR from 15.4 to 56.5. In contrast, filtering without correction reaches only 42.6 and 36.3 respectively. This indicates that coverage recovery is driven primarily by inference-time correction.

Data selection plays a different role by preserving text quality. Applying correction to an unfiltered draft reduces R-L to 27.3 and R-2 to 23.1, both below the uncorrected SFT baseline. This suggests that repairing a poorly grounded draft requires extensive changes that improve factual coverage but reduce reference overlap. With filtering, the initial draft is more reliable and requires fewer revisions. Consequently, the full model improves R-L and R-2 to 32.0 and 27.1 while retaining the coverage gains. Neither component therefore substitutes for the other. Iterative correction provides most of the coverage improvement, while filtering prevents this improvement from compromising text quality.

\subsection{Impact of Corrector}
\begin{figure}
    \centering
    \includegraphics[width=1.0\linewidth]{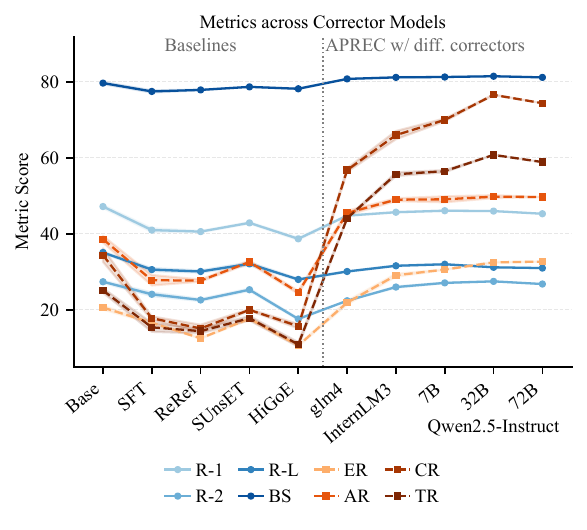}
    \caption{Performances across different Corrector.}
    \label{fig:corrector}
\end{figure}

We compare corrector variants of different sizes and architectures to examine how the choice of corrector affects performance, further validating the effectiveness of the proposed correction mechanism of \method. Results can be seen in Figure~\ref{fig:corrector}. Across different corrector models, text-quality metrics remain largely stable, while task-specific metrics improve substantially once any corrector is applied and consistently outperform all baseline models. Notably, even when Qwen2.5-7B-Instruct itself is used as the corrector for self-correction, applying the proposed mechanism to correct the outputs of the fine-tuned model already yields stable and substantial improvements over all baselines. Scaling the corrector up to Qwen2.5-72B brings little additional gain on most metrics, and even leads to a slight decrease on some of them. These results indicate that the performance improvement is driven mainly by the correction mechanism itself, allowing most of the gains to be achieved without relying on a larger corrector model.

\subsection{Iteration Times Analysis}

We compared our framework with fixed iteration budgets to evaluate both correction effectiveness and efficiency. The full model converges in only 3.22 iterations on average, with 66.0\% of the test instances converging within three rounds. Despite a computational cost close to fixed three-round correction, it consistently outperforms three-round setting across all metrics. This advantage arises because the stopping mechanism adapts the correction depth to each instance: simple cases terminate once no unsupported claims or residual evidence remain, whereas more difficult cases receive additional revisions. In contrast, blindly applying a fixed number of iterations either stops difficult cases too early or continues revising already stable summaries. These results show that \method achieves stronger overall performance with a small average iteration budget, providing an effective and efficient alternative to uniform iterative correction.

\section{Conclusion}

Our bidirectional audit reveals that the automatically constructed references in EventSum provide imperfect supervision for event-centric summarization. They contain both unsupported claims and substantial omissions of salient information, with omission being the more prevalent failure mode. Direct fine-tuning on these references provides no consistent improvement and may reduce source-grounded coverage. \method combines audit-guided data selection with residual evidence-grounded iterative correction. By aligning a traceable evidence bank with the current summary, it corrects unsupported content, recovers omitted information, and adaptively preserves verified claims. Its deterministic acceptance mechanism retains only revisions that improve source support or information coverage without degrading the other dimension. Experiments across multiple backbones demonstrate consistent improvements in text quality and event information coverage, particularly in causal and temporal recall. Further analyses confirm the complementary roles of data selection and inference-time correction, as well as the effectiveness of compact corrector models and adaptive stopping.
Future work will explore more robust evidence construction and salience estimation, extend \method to broader summarization settings, lower-resource languages, and multimodal event reports, and investigate whether its verified revisions can provide improved supervision for subsequent training.

\section*{Acknowledgments}
We thank all of our team members for their support and assistance. This work is supported by National Natural Science Foundation of China (62476150), and a grant from the Institute for Guo Qiang, Tsinghua University (2019GQB0003).


\bibliography{aaai2027}

\appendix

\section*{Ethical Considerations}

In this section, we discuss the potential ethical risks associated with generated summaries, data use, and AI-assisted writing as follows:
(1) \textbf{Reliability and potential risks.}
This work aims to improve the factual reliability and information coverage of event-centric summaries. Nevertheless, the proposed framework cannot fully eliminate unsupported or incomplete content, particularly when the data themselves contain omissions or insufficiently supported information. Generated summaries should therefore be carefully verified before use in high-stakes settings such as emergency response or public decision-making.
(2) \textbf{Data and privacy.}
Our experiments are conducted on the existing EventSum benchmark and involve neither the collection of new personal data nor additional human annotation. EventSum is publicly available and is constructed from public encyclopedia entries and open-source news articles. To the best of our knowledge, it contains no sensitive personal information, and its use in this study raises no additional privacy concerns.
(3) \textbf{Use of AI-assisted tools.}
We used GPT solely to polish the language and improve the clarity and readability of our paper and all AI-assisted revisions were carefully reviewed by the authors.

\section*{Limitations}

Although \method demonstrates consistent improvements in factual reliability and information coverage, its effectiveness is still subject to several practical and methodological constraints. We summarize the main limitations below and discuss directions for future improvement:
(1) \textbf{Dataset scope and generalizability.}
Our experiments focus on EventSum, whose automatically constructed references and human-annotated test set closely match our imperfect-supervision setting. Other datasets often lack fine-grained event, causal, and temporal annotations, making comparable evaluation difficult. The generalizability of \method to other datasets and domains therefore requires further study.
(2) \textbf{Dependence on evidence quality.}
\method relies on atomic fact extraction, evidence retrieval, and salience estimation. Implicit or cross-document facts may be missed, while inaccurate decomposition or alignment may produce unreliable residual evidence. Source-span verification reduces, but does not eliminate, such errors.
(3) \textbf{Inference cost and source limitations.}
Iterative correction remains more expensive than single-pass generation, despite adaptive stopping and compact correctors. Moreover, \method cannot detect errors, biases, or omissions already present in the source documents. Generated summaries should therefore be verified before use in high-stakes settings.

\section*{A. Data Audit Details}

\subsection*{A.1 Audit Framework}

The bidirectional audit uses Qwen2.5-72B-Instruct as the judge model. The same prompts, labeling criteria, and inference settings are applied across all data splits. To assess source support, each reference is decomposed into atomic claims, which are then verified against the source documents. To assess salient fact coverage, candidate facts are extracted from the source cluster, grounded in individual documents, and compared with the complete reference summary.

\subsection*{A.2 Atomic Claim and Source Fact Extraction}

Each reference is decomposed into independently verifiable atomic claims. Every claim expresses a single proposition while preserving essential qualifiers such as entities, time, location, and numerical values.

Candidate facts are extracted separately from the concatenated source cluster according to the seven event categories defined in the main text. These categories include time, location, person, casualty figures, cause, response, and impact. Repeated facts across documents are merged during extraction.

The concatenated source cluster is truncated to a maximum of 24,000 tokens for candidate fact extraction. During subsequent verification, each source document is processed independently with a maximum length of 4,000 tokens. This setting supports broad information extraction while preserving document level evidence traceability.

\subsection*{A.3 Source Support and Fact Grounding}

Each atomic claim is independently compared with every document in the corresponding cluster. The judge assigns one of three labels. A claim is labeled as \emph{supported} when all essential information can be verified from the document. It is labeled as \emph{partially supported} when the main subject or event is correct but a detail such as a number, date, location, or entity is missing or inconsistent. It is labeled as \emph{irrelevant} when the document does not contain information related to the claim.

The document level judgments are aggregated according to the strongest available evidence. A claim is labeled as supported at the cluster level if at least one document fully supports it. Otherwise, it is labeled as partially supported if at least one document provides partial evidence. A claim is labeled as unsupported when no document provides full or partial evidence. Following the stricter convention adopted in the main text, partially supported claims are treated as unsupported when computing $A_{\mathrm{sup}}$.

Because candidate facts are extracted jointly from multiple documents, the extraction process may occasionally synthesize information that is not supported by any individual source. We therefore apply the same document level verification procedure to every candidate fact. Facts without support in any source document are recorded as extraction noise and excluded from $\mathcal{F}(\mathcal{D})$.

When multiple facts in $\mathcal{F}(\mathcal{D})$ describe the same underlying information but contain conflicting values, such as a casualty figure revised in later reports, the value supported by the majority of relevant documents is retained. Minority variants are excluded. Candidate fact extraction and grounding are performed once for each document cluster and reused across all summary fields. This ensures that coverage scores are evaluated against the same set of source facts.

\begin{figure*}[t]
\centering
\includegraphics[width=0.8\linewidth]{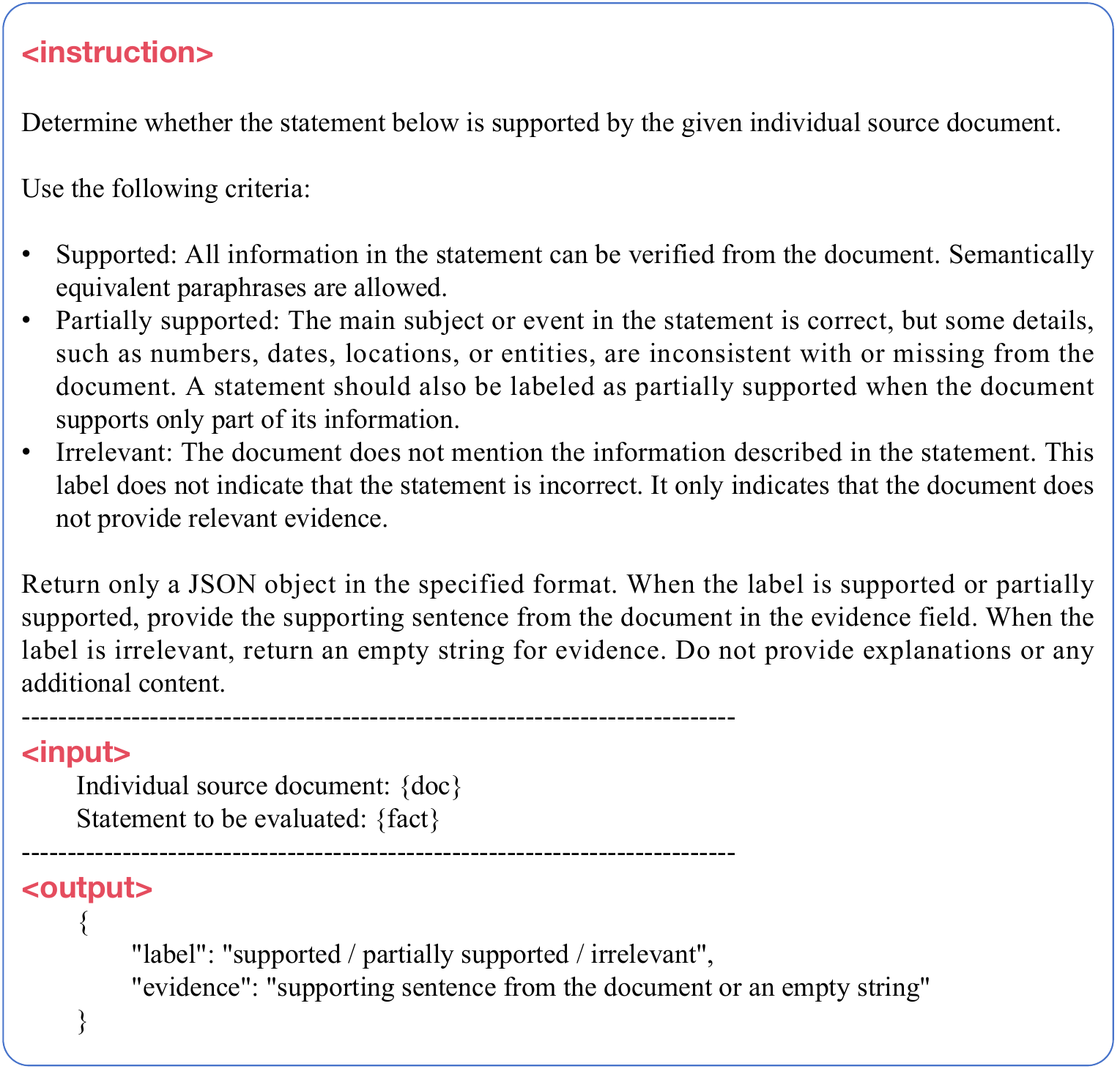}
\caption{English translation of the support assessment prompt.}
\label{fig:support}
\end{figure*}

The support assessment prompt is shown in Figure~\ref{fig:support}.

\subsection*{A.4 Coverage Assessment}

Each grounded fact is compared with the complete reference summary and labeled as \emph{covered}, \emph{partially covered}, or \emph{not covered}. Coverage is determined according to semantic equivalence rather than exact lexical overlap. Valid coverage includes paraphrases, synonymous expressions, abbreviations, alternative names, hierarchical location expressions, reordered descriptions, and equivalent unit conversions.

For example, ``12 people died'' and ``12 fatalities were reported'' are treated as equivalent. A fact is labeled as partially covered when the reference expresses its general meaning but omits a critical detail. A specific casualty count is therefore only partially covered by a general statement that casualties occurred. Similarly, a district level location is partially covered when only the containing city is mentioned.

Only facts labeled as \emph{covered} are included in $\mathcal{F}_{\mathrm{cov}}(\mathcal{D})$ when computing $A_{\mathrm{cov}}$. Facts labeled as \emph{not covered} are counted as omissions. Partially covered facts are recorded separately and are neither included as fully covered facts nor counted as complete omissions.

\begin{figure*}[t]
\centering
\includegraphics[width=0.8\linewidth]{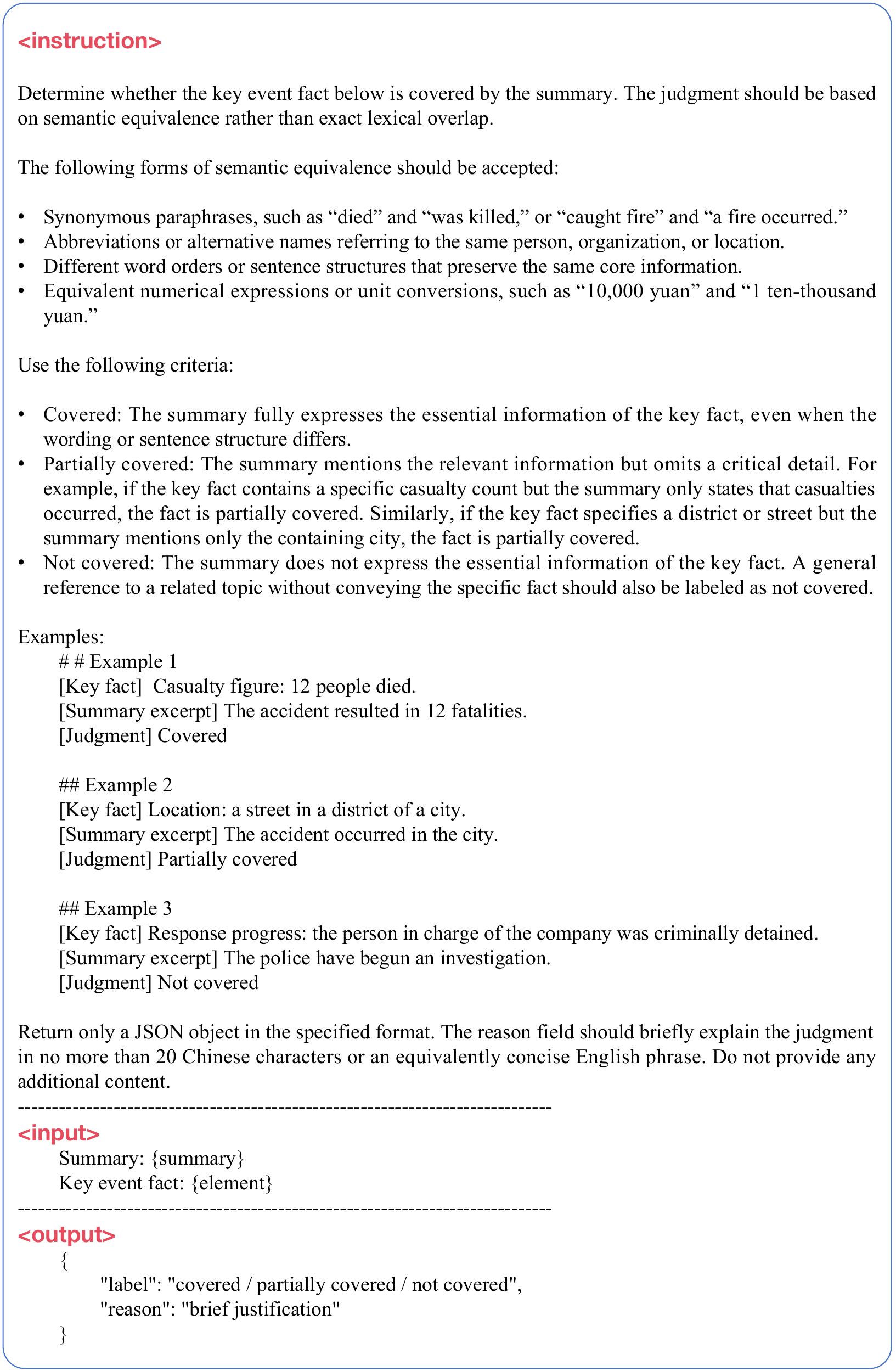}
\caption{English translation of the coverage assessment prompt.}
\label{fig:coverage}
\end{figure*}

The coverage assessment prompt is shown in Figure~\ref{fig:coverage}.


\subsection*{A.5 Corpus Level Aggregation}

Corpus level rates are computed by pooling all valid claims and grounded facts across instances. The unsupported claim rate is calculated by dividing the total number of unsupported and partially supported claims by the total number of valid claims. The omission rate is calculated by dividing the number of facts labeled as not covered by the total number of grounded facts. Partial coverage is reported separately.

Category specific omission rates are computed for each of the seven event categories. For each category, the number of omitted facts is divided by the total number of grounded facts assigned to that category.

When a judge call fails to produce a valid result, the affected claim or fact is excluded from the corresponding aggregate calculation rather than assigned a default label. Extraction noise is reported separately and is not included in the coverage denominator.

\section*{B. Implementation Details}

\subsection*{B.1 Method}

Algorithm~\ref{alg:method} presents the complete \method{} pipeline from audit guided draft generator training to iterative evidence alignment and correction during inference. Draft initialization follows the selection criteria in Eq.~(3) of the main text. The evidence bank is constructed once for each document cluster and reused throughout all correction rounds. The cost of each round is therefore dominated by bidirectional alignment and a single corrector call rather than repeated evidence retrieval. During iterative correction, a candidate is accepted only when it satisfies the improvement, edit budget, and grounding requirements of the acceptance mechanism in Eq.~(4).

\begin{algorithm}[t]
\caption{\method: Audit-Guided Selection and Iterative Correction}
\label{alg:method}
\begin{algorithmic}[1]
\footnotesize
\REQUIRE Pairs $\{(\mathcal{D}_i,Y_i)\}$; thresholds $\tau_s,\tau_c,\tau_w,\delta$; test cluster $\mathcal{D}$; budget $T$
\ENSURE Final summary $S_{\mathrm{final}}$

\STATE \textit{// Draft Initialization}
\STATE $\mathcal{T} \gets \{(\mathcal{D}_i,Y_i) : A_{\mathrm{sup}}(Y_i)\ge\tau_s,\ A_{\mathrm{cov}}(Y_i)\ge\tau_c\}$; fine-tune backbone on $\mathcal{T}$ with LoRA to get $G_\theta$; $S_0 \gets G_\theta(\mathcal{D})$

\STATE \textit{// Evidence Bank Construction}
\STATE Decompose $\mathcal{D}$ into candidate facts under the fixed 7-category taxonomy; for each fact $f$ retrieve its strongest-support span $e$, position $r$, salience $w$
\STATE $\mathcal{B} \gets \{(f,e,r,w) : f\text{ grounded in} \ge 1 \text{ doc},\ w\ge\tau_w\}$

\STATE \textit{// Iterative Alignment and Correction}
\FOR{$t = 0,1,\dots,T-1$}
\STATE Decompose $S_t$ into atomic claims; label each against every document in $\mathcal{D}$ via the strongest-evidence rule
\STATE $\mathcal{U}_t \gets$ claims not labeled supported \textit{(partial counts as unsupported)}; $\mathcal{P}_t \gets$ claims labeled supported
\STATE For each $f \in \mathcal{B}$, label its coverage in $S_t$ \textit{(paraphrase/unit-equivalent allowed)}; $\mathcal{R}_t \gets$ facts labeled not covered
\IF{$\mathcal{U}_t = \emptyset$ \textbf{and} $\mathcal{R}_t = \emptyset$} \STATE \textbf{break} \textit{// convergence} \ENDIF
\STATE $\widetilde{S}_{t+1} \gets R_\phi(S_t, \mathcal{U}_t, \mathcal{R}_t, \mathcal{B})$, revising only $\mathcal{U}_t \cup \mathcal{R}_t$, keeping $\mathcal{P}_t$ unchanged
\STATE Re-align $\widetilde{S}_{t+1}$ against $\mathcal{B}$ as above to obtain $\widetilde{\mathcal{U}}_{t+1}, \widetilde{\mathcal{R}}_{t+1}$
\STATE $\mathit{improved} \gets |\widetilde{\mathcal{U}}_{t+1}|{\le}|\mathcal{U}_t| \wedge |\widetilde{\mathcal{R}}_{t+1}|{\le}|\mathcal{R}_t| \wedge (\text{strict decrease in either})$
\STATE $\mathit{bounded} \gets \mathrm{EditRatio}(\widetilde{S}_{t+1},S_t){\le}\delta$;\ $\mathit{grounded} \gets$ all new entities/numbers/locations/times are supported by $\mathcal{D}$
\STATE $S_{t+1} \gets \widetilde{S}_{t+1}$ \textbf{if} $\mathit{improved}\wedge\mathit{bounded}\wedge\mathit{grounded}$ \textbf{else} $S_t$ \textit{// reject: process continues}
\ENDFOR
\STATE \textbf{return} $S_{\mathrm{final}} \gets S_t$
\end{algorithmic}
\end{algorithm}

\subsection*{B.2 Draft Generator Fine-tuning}

The draft generator $G_\theta$ is obtained by fine-tuning each backbone on the subset of training instances satisfying the audit based selection criteria in Eq.~(3), namely $A_{\text{sup}}(Y) \geq \tau_s = 0.9$ and $A_{\text{cov}}(Y) \geq \tau_c = 0.7$. Instances falling below either threshold are removed rather than down weighted. This prevents the draft generator from directly learning from references with insufficient source support or salient fact coverage. The filtering procedure retains 771 training instances and 102 validation instances.

\paragraph{Training configuration.}
We independently fine-tune Qwen2.5-7B-Instruct, GLM-4-9B-Chat, and InternLM3-8B-Instruct on the filtered subset. Training is implemented with LLaMA-Factory and DeepSpeed ZeRO-2 through \texttt{torch.distributed.run} on a single node equipped with four NVIDIA A100 80GB GPUs.

LoRA is applied to all linear layers using \texttt{lora\_target=all}, while the base model parameters remain frozen. The rank, scaling factor $\alpha$, and dropout are not explicitly overridden and therefore follow the LLaMA-Factory defaults. These values are rank 8, $\alpha=16$, and dropout 0.

Each model is trained for 2 epochs with an initial learning rate of $5\times10^{-5}$, a cosine learning rate schedule, and a warmup ratio of 0.1. The per device batch size is 2, with no gradient accumulation across the four GPUs. This yields an effective batch size of 8. Training uses BF16 precision and a maximum input length of 8{,}192 tokens. Evaluation and checkpointing are performed once per epoch. No training seed is explicitly specified, so the implementation uses the LLaMA-Factory default seed of 42.

\paragraph{Reported variation.}
Each backbone is fine-tuned once on the audit filtered training set. The mean and standard deviation in Table~1 are computed from three decoding runs using the same fine-tuned checkpoint. They therefore reflect variation during generation rather than variation across independently trained LoRA adapters.

\subsection*{B.3 Inference-Time Configuration}

At inference time, \method{} alternates between evidence alignment and evidence constrained revision until convergence or until the iteration budget $T$ is reached. The procedure starts from the initial summary generated by $G_\theta$ and follows Algorithm~\ref{alg:method}.

\begin{figure*}[t]
\centering
\includegraphics[width=0.55\linewidth]{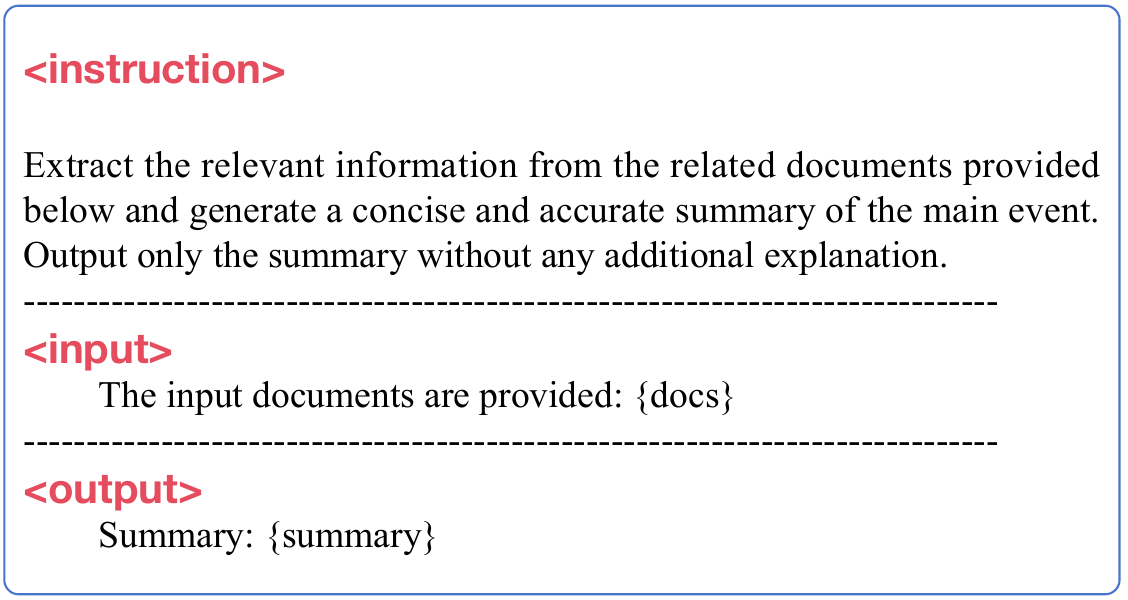}
\caption{Initial summary generation prompt translated into English.}
\label{fig:gen}
\end{figure*}

The initial summary generation prompt is shown in Figure~\ref{fig:gen}.

\paragraph{Evidence bank construction.}
The evidence bank $\mathcal{B}$ is constructed once for each document cluster before the first correction round. Candidate facts are extracted according to the same seven event categories used in the Data Audit. These categories include time, location, person, casualty, cause, response, and impact. Each candidate fact is retained only when it is grounded in at least one source document, following the same criterion as $\mathcal{F}(D)$ in the audit setup.

The evidence bank is reused throughout all correction rounds. Later iterations therefore recompute only the alignment between the current summary and the fixed evidence bank rather than extracting source facts again. The specific procedures used to retrieve supporting spans and estimate salience should be reported together with the definitions of $w$ and $\tau_w$.

\paragraph{Corrector input construction.}
At each round, the corrector $R_\phi$ receives the current summary $S_t$, the unsupported claim set $\mathcal{U}_t$, and the residual evidence set $\mathcal{R}_t$ together with the associated source spans from $\mathcal{B}$. The prompt also instructs the corrector to preserve claims in the preservation set $\mathcal{P}_t$. The corrector revises unsupported content, incorporates missing salient information, and avoids unnecessary changes to verified content.

\begin{figure*}[t]
\centering
\includegraphics[width=0.8\linewidth]{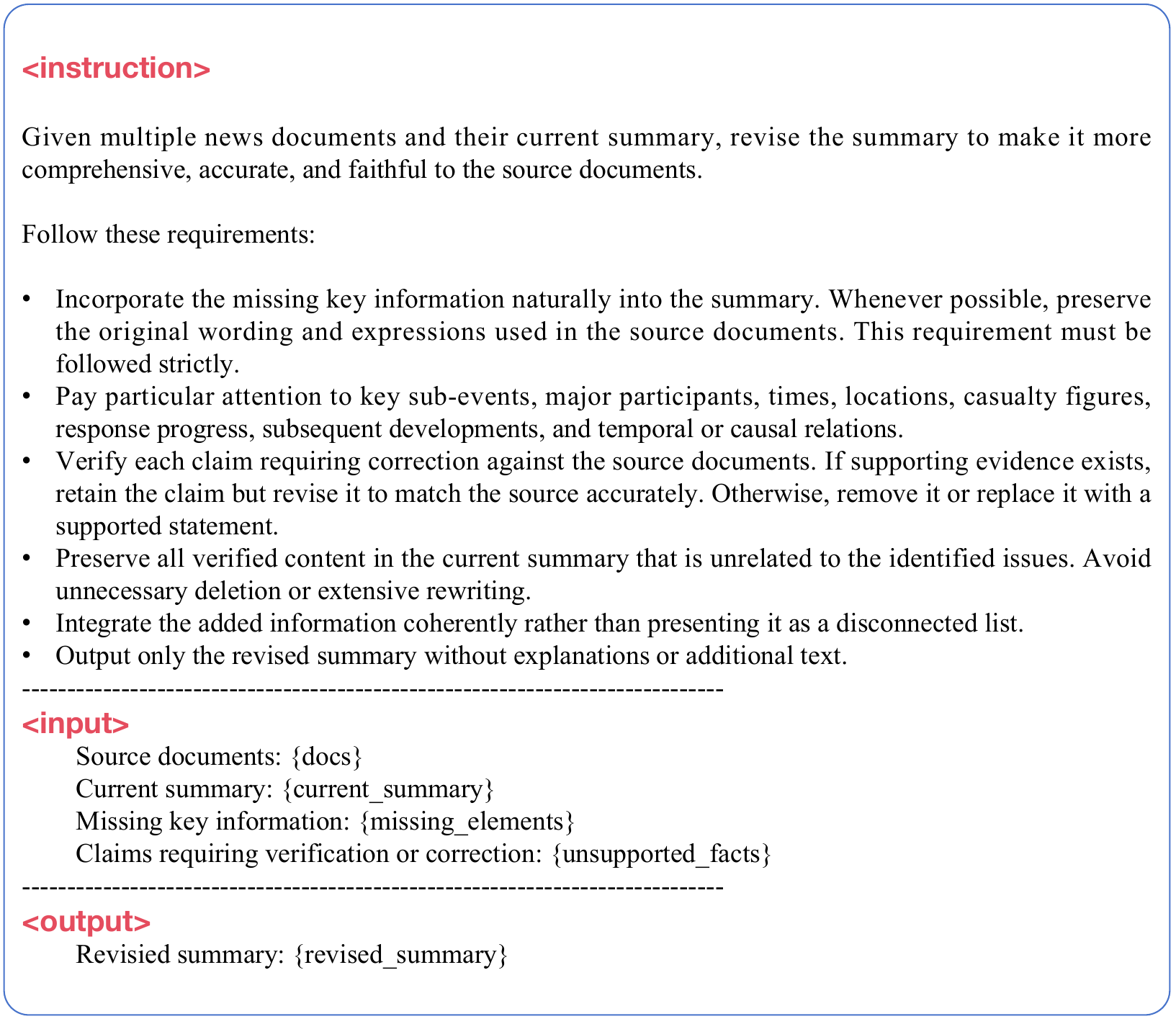}
\caption{Correction prompt translated into English.}
\label{fig:correct}
\end{figure*}

The correction prompt is shown in Figure~\ref{fig:correct}.

\paragraph{Iteration budget and acceptance criterion.}
The iteration budget is $T = 10$. Convergence, i.e., $\mathcal{U}_t = \emptyset$ and $\mathcal{R}_t = \emptyset$, is reached before the budget is exhausted for most instances. This result is consistent with the average of 3.22 iterations and the 66.0

A candidate is accepted only when it satisfies all three conditions in Algorithm~\ref{alg:method}. First, it must not increase $|\mathcal{U}_t|$ or $|\mathcal{R}_t|$ and must strictly reduce at least one of them, as defined in Eq.~(4). Second, the edit ratio between the current summary and the candidate must not exceed $\delta$. Third, every newly introduced entity, number, location, and time expression must be directly supported by $\mathcal{D}$. A candidate that violates any condition is rejected. In this case, $S_{t+1}=S_t$, and correction continues under the remaining iteration budget rather than terminating immediately.

When a candidate is rejected, the current summary and its associated alignment results are carried into the next round. The corrector uses a temperature of 0.7, which introduces sampling variation and allows subsequent rounds to generate alternative revisions from the same evidence.

\paragraph{Corrector configuration.}
Unless otherwise stated, the corrector $R_\phi$ used for the main results in Table~1 has the same backbone as the corresponding draft generator. This produces a self correction setting.

The Impact of Corrector analysis additionally evaluates GLM-4-9B-Chat, InternLM3-8B-Instruct, and Qwen2.5-Instruct models at the 7B, 32B, and 72B scales. These models are used as alternative correctors for drafts generated by the fine-tuned Qwen2.5-7B-Instruct model. Only the corrector is changed, while the draft generator, evidence bank, and acceptance procedure remain fixed.

Generation uses a temperature of 0.7 and a maximum generation length of 1{,}024 tokens. The top-$p$ value is not explicitly overridden and therefore follows the decoding backend default of 1.0. The same decoding configuration is used for draft generation and correction unless otherwise stated.

\paragraph{Inference execution.}
Inference is performed on four NVIDIA A100 80GB GPUs. Each invocation uses a batch size of 32.
The three runs reported for each backbone in Table~1 are produced through three sequential invocations using the same fine-tuned checkpoint. The resulting scores are used to report the mean $\pm$ standard deviation across the three decoding runs.

\subsection*{B.4 Baseline Implementation Details}

SUnsET, ReRef, and HiGoE were not originally designed for Chinese event centric multi document summarization. We retain their core algorithmic pipelines while adapting the language and domain specific components required for EventSum. These components include tokenizers, discourse parsers, semantic encoders, and prompts. Each baseline is paired with the same three backbones used by \method{} so that the comparison primarily reflects differences between summarization methods rather than backbone selection.

\paragraph{SUnsET.}
EventSum does not provide span level evidence annotations. We therefore construct weak evidence supervision by matching each reference sentence to its most relevant source spans according to lexical overlap and numerical consistency. We use a match score threshold of 0.3 and retain at most 10 spans for each event. Instances whose overall citation coverage falls below 0.25 are removed. Only the training and validation references are used to construct this supervision. The resulting data are converted into the original evidence and response format.

We retain the released LoRA configuration with rank 16, $\alpha=16$, dropout 0.05, and adaptation of all linear layers. The joint evidence and summary generation model is fine-tuned for 3 epochs with a learning rate of $5\times10^{-5}$, an effective batch size of 4, and BF16 precision. The training context length is 16{,}384 tokens. During inference, the context length is 32{,}768 tokens with a 1{,}000 token overlap between adjacent chunks. Decoding uses temperature 0.7, top-$p$ 0.9, and a maximum generation length of 1{,}024 tokens.

\paragraph{ReRef.}
We replace the English specific components of ReRef with Chinese or multilingual alternatives while preserving its document ranking and discourse unit filtering pipeline. UniRST with the \texttt{zho.rst.gcdt} relation set and an XLM-RoBERTa-Large encoder replaces the DMRST discourse parser for elementary discourse unit segmentation. This component is used only during preprocessing and is not further trained.

BGE-base-zh-v1.5 replaces the original similarity model and provides a frozen supervision signal for ranking and filtering. A frozen Chinese Longformer replaces the LED or Longformer component of PRIMERA for document and discourse unit representations.

Only the task specific ranking and filtering modules are trained. These modules include the discourse unit and document representation transformations, gated document pooling, cross document attention, and the discourse unit scorer. We optimize the original document ranking and discourse unit filtering objectives for 3 epochs with a learning rate of $1\times10^{-3}$, a chunk length of 1{,}024, and 10 queries per instance.

The generation backbones are then fine-tuned with LoRA using rank 16, scaling factor $\alpha=32$, dropout 0.05, and a learning rate of $2\times10^{-4}$. Training is conducted for 3 epochs with an effective batch size of 8 and a maximum input length of 4{,}096 tokens. Decoding uses temperature 0.7 and a maximum generation length of 1{,}024 tokens.

\paragraph{HiGoE.}
For HiGoE, Chinese source documents are divided into chunks of 256 tokens with an overlap of 32 tokens. The original retriever is replaced with multilingual Contriever. The proposition generation, filtering, and community summarization prompts are translated into Chinese.

DeepSeek-Flash generates 30 candidate propositions for each sample. An LLM based reviewer filters the candidates using an acceptance threshold of 3.5. Six graph nodes are retrieved for each inference query.

The original paper does not specify the exact cross community top-$k$ penalty. We therefore adopt a deterministic approximation. The highest similarity node is first selected from each community. The remaining retrieval positions are then filled according to the overall similarity ranking of the pooled candidates. We report this implementation choice explicitly because it approximates a component that is not fully specified in the original method.

Only the graph encoder is trained. In the absence of an EventSum specific configuration, we follow the WCEP hyperparameters. These include dropout 0.1 and an initial ranking loss coefficient of 0.7. Training is conducted for 300 epochs with a batch size of 32 and a learning rate of $10^{-3}$. Decoding uses temperature 0.1, top-$p$ 0.9, and a maximum generation length of 1{,}024 tokens.

\paragraph{Reproduction fidelity.}
All three baselines require language or task specific adaptations before they can be applied to EventSum. We retain their principal modeling and optimization procedures whenever possible. When a component required by our setting is not specified in the original work, we adopt a conservative and documented substitute and report the corresponding implementation choice explicitly.


\end{document}